\documentclass[10pt,twocolumn,letterpaper]{article}

\usepackage{cvpr}                

\usepackage{cuted}     
\usepackage{currfile}  
\usepackage{float}     

\makeatletter
\patchcmd{\@maketitle}{\vskip .375in}{\vspace*{-10pt}}{}%
  {\PackageError{paper}{Could not adjust title top spacing}{Check cvpr.sty}}
\patchcmd{\@maketitle}{\vspace*{24pt}}{\vspace*{10pt}}{}%
  {\PackageError{paper}{Could not adjust title-author spacing}{Check cvpr.sty}}
\patchcmd{\@maketitle}{\vskip .5em}{\vskip 0pt}{}%
  {\PackageError{paper}{Could not adjust author bottom spacing}{Check cvpr.sty}}
\patchcmd{\@maketitle}{\vspace*{12pt}}{\vspace*{0pt}}{}%
  {\PackageError{paper}{Could not adjust title bottom spacing}{Check cvpr.sty}}
\makeatother

\usepackage[textsize=scriptsize]{todonotes}
\definecolor{cvprblue}{rgb}{0.21,0.49,0.74}
\usepackage[pagebackref,breaklinks,colorlinks,allcolors=cvprblue]{hyperref}

\def\paperID{*****}
\def\confName{CVPR}
\def\confYear{2027}

\title{High-Speed Human Reconstruction with Events and Frames}

\author{%
Samuel Francis Wallace,* \quad Roberto Pellerito* \quad Davide Scaramuzza\\
Robotics and Perception Group, University of Zurich, Switzerland\\
}

\begin{document}
\maketitle

\begingroup
\setlength{\stripsep}{6pt plus 2pt minus 2pt}
\begin{strip}
\centering
\includegraphics[width=1.00\linewidth]{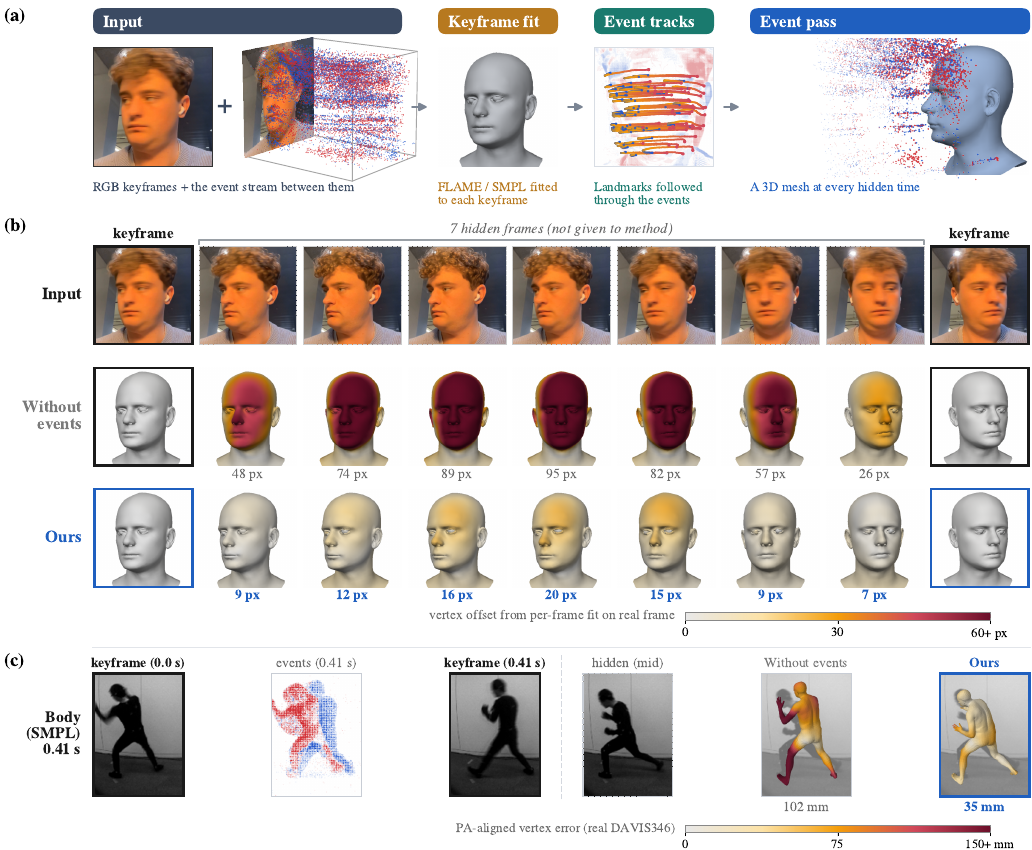}
\captionsetup{hypcap=false}
\captionof{figure}{\textbf{(a)}~EHR fits FLAME/SMPL to sparse keyframes, tracks points through intervening events, and fits 3D meshes at hidden timestamps (3D events illustrative). \textbf{(b)}~Selected EventHead fast head turn (stride~8; seven hidden frames); colour: vertex offset from per-frame fit (reference), numbers: landmark error (px). \textbf{(c)}~Same scheme on SMPL bodies (selected real DAVIS346 kickboxing interval, 0.41\,s gap; Without events vs.\ Ours); colour: PA-aligned vertex error, numbers: frame PA-MPJPE.}
\captionsetup{hypcap=true}
\label{fig:teaser}%
\end{strip}
\endgroup

\begingroup
\renewcommand{\thefootnote}{}
\footnotetext{\textsuperscript{*}Equal contribution. This work was supported by the European Union’s Horizon Europe
Research and Innovation Programme under grant agreement No. 101120732 (AUTOASSESS), the European Research Council (ERC) under grant agreement No. 864042 (AGILEFLIGHT).}
\endgroup

\begin{abstract}
Classical 3D reconstruction of faces and bodies is fundamentally limited by standard camera frame rates. During rapid motions, such as a quick head turn, a kick, or a blink, critical information is lost in the blind time between frames, causing severe temporal aliasing. 
We present Event-based Human Reconstruction (EHR), which reconstructs 3D faces and bodies at high temporal resolution by combining an RGB camera with an event camera. EHR propagates RGB keypoints using an event-based neural point tracker, fits parametric models to the tracks, and refines the meshes via a novel mesh-derived contrast-maximization objective.
EHR reduces head mesh error by 14\% compared with event-based frame synthesis and 44\% compared with linear interpolation. On human body reconstruction, it reduces joint error by 15\% compared with reconstruction without events and 20\% compared with the best events-only method achieving a new state of the art.
To address the scarcity of event-based evaluation data, we introduce EventHead and eNeRSemble, two novel datasets featuring synchronized event streams and RGB images.
Code and dataset are available here \href{https://github.com/uzh-rpg/EHR}{https://github.com/uzh-rpg/EHR}.



\end{abstract}

\section{Introduction}
\label{sec:intro}

Standard frame-based 3D facial tracking is fundamentally limited by native camera frame rates. This limitation induces severe temporal aliasing, missing the critical inter-frame motion necessary for high-fidelity performance capture; a requirement for applications ranging from film animation and visual effects~\cite{Beeler2011Medusa} to real-time virtual avatars~\cite{liang2026selfieavatarrealtimeheadavatar, Xu2024NeuralHeads}. Closing this temporal gap is challenging due to the exceptionally rapid nature of facial dynamics. A human blink completes in 100--400\,ms, jaw opening changes measurably within 30\,ms, and fast head and body rotations sweep through tens of degrees per frame.

Current monocular methods excel at reconstructing 3D face meshes from individual RGB frames using parametric models like FLAME~\cite{FLAME}. Concurrently, event cameras~\cite{Gallego20pami}, which asynchronously report brightness changes with microsecond resolution, have driven advances in high-speed body capture~\cite{EventCap} and 3D scan reconstruction~\cite{Kohyama2024HumanScan, EVAC3D}. The next frontier is bringing this sub-frame temporal resolution to 3D facial mesh reconstruction. The primary stumbling block is the reliance on interpolation. Standard methods resort to linear parameter interpolation between frames, assuming constant velocity and failing on the highly non-linear trajectories of real facial motion. A natural alternative is event-based frame interpolation (\eg TimeLens~\cite{TimeLens}) to synthesize intermediate RGB frames prior to face tracking. However, this approach degrades at higher temporal super-resolutions; synthesized images lose structural coherence, and because every frame is reconstructed independently the resulting trajectory jitters: in our experiments its acceleration error is three to five times that of our method.

To overcome these limitations, we present Event-based Human Reconstruction (EHR). Crucially, we are the first to combine event streams with RGB images to achieve 3D face mesh reconstruction at sub-frame temporal resolution, and we show that the same pipeline extends directly to 3D full-body reconstruction. Our key idea bypasses image synthesis entirely to operate directly on the event data. The EHR pipeline uses a neural point tracker (ETAP~\cite{ETAP}) to propagate facial landmarks through events between RGB keyframes, fitting smooth B-spline trajectories to the output. We then recover full 3D mesh sequences via a two-pass FLAME~\cite{FLAME} optimization: camera pose and expression are fitted on keyframes, followed by intermediate fitting of head rotation, jaw and expression. This intermediate step is guided by the event-tracked landmarks, a novel contrast maximization objective~\cite{Gallego18cvpr} derived directly from the 3D head mesh flow. To address the scarcity of multi-modal training data, we introduce EventHead, a novel dataset featuring synchronized event streams and RGB images for face reconstruction.

Extensive experiments validate that operating directly on event data resolves the vulnerabilities of frame-level interpolation. Evaluations across sequences of standard and rapid facial motions show that the contribution of the events grows with the motion between keyframes. Against the strongest non-event baseline---linear interpolation between keyframes utilizing EHR's own iterative FLAME fitter---the events reduce the 3D mesh error on the head rotations of the NeRSemble~\cite{Kirschstein2023nersemble} dataset from 6.84 to 3.84\,mm at an $8\times$ temporal super-resolution, and by 17.3\,mm at 32x. Furthermore, at an $8\times$ temporal super-resolution, EHR is more accurate than event-based frame synthesis~\cite{Kim_2023_CVPR} followed by a state-of-the-art tracker~\cite{schoneveld2025sheap} (3.84 versus 4.44\,mm), and halves its landmark error during rapid head motions on captured video (10.3 versus 20.5\,px). Furthermore, on captured sequences at a stride of 8, EFR effectively eliminates detection failures (maintaining a 0.6\% failure rate versus 52\% for TimeLens-based methods) and reduces landmark error by 32\% during rapid head motions compared to linear parameter interpolation.

EHR is not specific to the face. With the SMPL body model~\cite{SMPL} in place of FLAME, the same pipeline of keyframes, event tracks and intermediate fitting, evaluated on the EventPointMesh benchmark~\cite{hori2024eventpointmesh}, reconstructs the hidden frames between keyframes 0.4\,s apart with a joint error of 48.0\,mm, against 56.7\,mm without events and 58.9\,mm for the events-only state of the art, which processes the events of every frame.

In summary, our key contributions are:
\begin{itemize}
\item The first pipeline combining event streams and RGB frames for 3D face mesh reconstruction.
\item A two-pass optimization scheme combining event-tracked landmarks with an optional contrast maximization loss derived from FLAME mesh flow, utilizing events as both a tracking and fitting signal for inter-frame reconstruction.
\item EventHead and eNeRSemble: two novel multi-modal datasets specifically designed for face mesh reconstruction using synchronized events and RGB images.
\item An application of EHR to the SMPL body model, which improves on the events-only state of the art on the EventPointMesh benchmark, which is recorded with real event cameras.
\end{itemize}

\section{Related Work}
\label{sec:related}

\paragraph{3D Morphable Face Models.}
Blanz and Vetter~\cite{BlanzVetter1999} introduced 3D morphable face models as linear combinations of basis shapes learned via PCA on aligned 3D scans. The SMPL body model~\cite{SMPL} later combined a learned identity shape space with articulated joints and pose-dependent corrective blendshapes. FLAME~\cite{FLAME} adapted this formulation to the head, factorising facial variation into identity shape, pose (jaw and global rotation), and expression parameters across 5023 vertices with dedicated jaw, neck, and eyeball joints. DECA~\cite{DECA} regresses FLAME expression, pose, and coarse shape from a single RGB image in real time (${\sim}$120\,fps), while MICA~\cite{MICA} improves metrically accurate identity shape estimation by leveraging a pre-trained face recognition network~\cite{ArcFace}. However, these methods operate per-frame and do not model temporal dynamics between frames. We use FLAME as our face model with the more recent SHeaP~\cite{schoneveld2025sheap} providing initialisation, and extend fitting to sub-frame timesteps guided by event data.

\paragraph{Event-based 3D Reconstruction.}
Recent work has applied event cameras to 3D human body reconstruction, but these methods are fundamentally unsuited for facial tracking. EventCap~\cite{EventCap} performs monocular 3D body capture at up to 1000\,fps by combining event trajectory generation with hybrid batch pose optimisation and silhouette-based ICP refinement over the SMPL~\cite{SMPL} body model. However, EventCap relies on silhouette contours that facial expressions---sub-centimetre non-rigid surface deformations---do not produce, and SMPL's head region contains too few vertices to capture expression. Kohyama~\etal~\cite{Kohyama2024HumanScan} reconstruct 3D human scans from events alone using a moving camera orbiting a stationary subject, performing voxel carving followed by SMPL fitting; the authors note that voxels ``do not reproduce fine structures, such as fingertips or concave surfaces like faces.'' EvAC3D~\cite{EVAC3D} introduces Apparent Contour Events for continuous voxel carving of rigid objects, also requiring a moving camera and static scene. All three methods target full-body shape using SMPL rather than a face-specific model, and none addresses the standard facial tracking configuration of a moving subject before a fixed camera. Learned regressors recover the SMPL body from events as well: EventHPE~\cite{zou2021eventhpe} from events and optical flow given an initial frame-based estimate, and EventPointMesh~\cite{hori2024eventpointmesh} from event point clouds alone. Our work fills this gap by combining event-based point tracking with the FLAME face model, and \S\ref{sec:body} shows that the same scheme applied to SMPL improves on EventPointMesh on its own benchmark.

\paragraph{Event-based Frame Interpolation.}
TimeLens~\cite{TimeLens} introduced event-based video frame interpolation (VFI), synthesising intermediate frames by combining flow-warped keyframes with a learned synthesis branch fused via pixel-wise attention weights. TimeLens++~\cite{TimeLensPP} improved temporal consistency with multi-scale feature-level fusion, while TimeLens-XL~\cite{TimeLensXL} decomposed motion into multi-step small displacements for real-time large-motion handling. A natural baseline for sub-frame facial reconstruction is to synthesise intermediate RGB frames via VFI and run per-frame face fitting~\cite{DECA} on each. However, all TimeLens variants operate in pixel space and produce artefacts when the temporal gap between keyframes grows large. In our evaluation at stride~8, TimeLens fails to produce frames on which a face can be detected in 49--63\% of cases, making this approach unreliable for high-temporal-resolution facial tracking.

Subsequent work has improved interpolation quality along several axes: CBMNet~\cite{Kim_2023_CVPR} learns cross-modal asymmetric bidirectional motion fields, TimeTracker~\cite{liu2025timetracker} tracks continuous point trajectories to cope with non-linear motion, and diffusion-based methods repurpose large pre-trained video priors for event-guided synthesis~\cite{chen2025repurposing,zhang2025egvd}.  All of these methods output 2D frames; none recovers 3D geometry, so a face tracker applied to their output inherits whatever structural incoherence the synthesised images contain (\S\ref{sec:robustness}).  We compare directly against CBMNet in \S\ref{sec:nersemble} and \S\ref{sec:robustness}.

\paragraph{Contrast Maximisation.}
Contrast maximisation (CM)~\cite{Gallego18cvpr} recovers motion parameters from events by maximising the sharpness of an image of warped events (IWE): correct motion parameters warp events to a common reference time, producing sharp edges and high variance, while incorrect parameters spread events into blur. This self-supervised principle has been applied to optical flow, depth, and ego-motion estimation~\cite{Gallego20pami, Stoffregen19cvpr}. Closest to our own use of CM, Hamann \etal~\cite{hamann2024motionprior} pair the CM objective with a non-linear trajectory prior to estimate dense continuous-time motion; their warp is a free per-pixel trajectory field, whereas we constrain it to the FLAME expression manifold so that the recovered motion is by construction a plausible 3D face deformation. We extend CM to 3D face model fitting: the FLAME mesh provides a differentiable warp function whose expression and jaw parameters determine per-event optical flow via mesh rasterisation and 3D interpolation. IWE variance gradients back-propagate through this chain to update FLAME parameters directly, providing event-based supervision that requires no landmarks or RGB frames at intermediate timesteps.


\section{Method}
\label{sec:method}

\subsection{Overview}
\label{sec:overview}

EHR takes synchronised RGB frames and an event stream as input and produces the parametric head model (FLAME~\cite{FLAME}) parameters at any continuous query timestamp $t$ within the capture window.  A subset of RGB frames is designated as \emph{keyframes}; the FLAME parameters at any other timestamp are reconstructed from the events and the keyframe fits.

The pipeline proceeds in three stages.
\textbf{(1) Preprocessing:} MediaPipe~\cite{MediaPipe} detects 478 facial landmarks on each keyframe, from which a 68-point subset aligned with the FLAME landmark definition is extracted; ETAP~\cite{ETAP} tracks these landmarks through the event stream between keyframe pairs; cubic B-splines fit to the trajectories, providing smooth landmark observations at arbitrary sub-frame timesteps.
\textbf{(2) Pass~1 -- Keyframe fitting:} FLAME is fitted on each keyframe using the detected landmarks and photometric supervision, with SHeaP~\cite{schoneveld2025sheap} providing the initial expression, jaw and head pose.
\textbf{(3) Pass~2 -- Intermediate fitting:} Head rotation, jaw and expression parameters are optimised at each intermediate timestep using the event-tracked landmarks as supervision and an optional contrast maximisation (CM) loss derived from FLAME mesh flow through the event stream.
\S\ref{sec:body_method} applies the same three stages to the body.

\subsection{Background: Parametric Head Model}
\label{sec:flame}

FLAME~\cite{FLAME} is a parametric head model that represents facial shape, pose, and expression as a differentiable function over $N{=}5023$ vertices.  The model is defined as:
\begin{equation}\label{eq:flame}
  M(\boldsymbol{\beta}, \boldsymbol{\theta}, \boldsymbol{\psi}) = W\!\bigl(T_P(\boldsymbol{\beta}, \boldsymbol{\theta}, \boldsymbol{\psi}),\; \mathbf{J}(\boldsymbol{\beta}),\; \boldsymbol{\theta},\; \mathcal{W}\bigr),
\end{equation}
where $W$ is a standard linear blend skinning (LBS) function, $\mathbf{J}(\boldsymbol{\beta})$ are the joint locations for $K{=}4$ joints (jaw, neck, two eyeballs), $\mathcal{W}$ are the blend weights, and the posed template is:
\begin{equation}\label{eq:flame_tp}
  T_P(\boldsymbol{\beta}, \boldsymbol{\theta}, \boldsymbol{\psi}) = \bar{\mathbf{T}} + B_S(\boldsymbol{\beta};\, \mathbf{S}) + B_P(\boldsymbol{\theta};\, \mathcal{P}) + B_E(\boldsymbol{\psi};\, \mathcal{E}).
\end{equation}
Here $\bar{\mathbf{T}} \in \mathbb{R}^{3N}$ is the mean template, $B_S$ adds identity shape variation from learned PCA bases $\mathbf{S}$ controlled by $\boldsymbol{\beta} \in \mathbb{R}^{300}$, $B_P$ adds pose-dependent corrective blendshapes from $\mathcal{P}$ given joint rotations $\boldsymbol{\theta}$ (axis-angle per joint), and $B_E$ adds expression blendshapes from $\mathcal{E}$ controlled by $\boldsymbol{\psi} \in \mathbb{R}^{100}$.  Each blendshape function is a linear combination of its respective basis vectors.

\subsection{Preprocessing}
\label{sec:preprocessing}

\paragraph{Landmark detection.}
We detect 478 facial landmarks per keyframe with MediaPipe~\cite{MediaPipe} and convert to a 68-point subset aligned with the FLAME landmark definition, plus 10 iris landmarks for eye fitting.

\paragraph{Event-based tracking.}
ETAP~\cite{ETAP} tracks the keyframe landmarks through the event stream between consecutive keyframe pairs, forward from the first keyframe and backward from the second.  Events are converted to mixed-density voxel stacks ($B{=}10$ temporal bins, 20\,000 events per stack) and processed in sliding windows of 8 timesteps with 6 refinement iterations, producing sub-frame landmark position estimates across each keyframe interval.

\begin{figure}[t]
  \centering
  \includegraphics[width=0.88\linewidth]{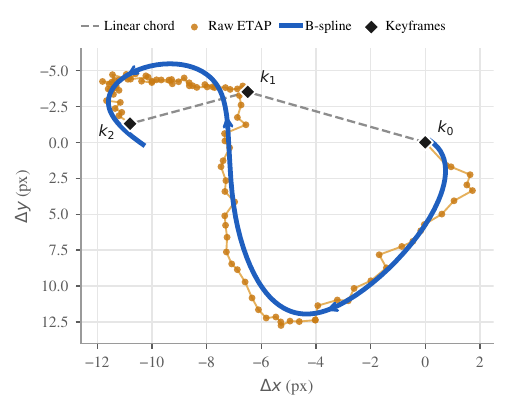}
  \caption{Raw ETAP samples (amber) trace the landmark's 2D path between keyframes ($k_0, k_1, k_2$) with sub-frame jitter; a fitted cubic B-spline (blue) recovers a smooth trajectory that can be queried at arbitrary sub-frame timesteps.  Upper-eyelid landmark during a blink (EventHead S3, stride~8).}
  \label{fig:spline}
\end{figure}

\paragraph{B-spline smoothing.}
The raw ETAP trajectories exhibit a systematic sawtooth pattern from sliding-window processing (Figure~\ref{fig:spline}).  We smooth each landmark trajectory by fitting a cubic B-spline (degree 3, smoothing factor $s{=}500$) to the per-frame median positions of the ETAP sub-frame estimates.  The resulting splines can be evaluated at arbitrary timesteps providing the landmark observations for Pass 2.  

\subsection{Keyframe Fitting (Pass~1)}
\label{sec:keyframe}

On each keyframe, SHeaP~\cite{schoneveld2025sheap} predicts the FLAME parameters from the image.
We keep its expression, jaw pose and head rotation, and fit the remaining quantities, the camera, the eye pose and the appearance, by minimising a weighted landmark reprojection loss and a photometric L1 loss within a face mask with Adam~\cite{Kingma15iclr}.
The keyframe fits are not modified afterwards: they anchor both ends of every interval.
Region weights and iteration counts follow Peizhi Yan's public FLAME-head-tracker codebase~\cite{Yan_2025_WACV} which Pass~1 builds on; we did not tune these for this work.

\subsection{Intermediate Frame Fitting (Pass~2)}
\label{sec:intermediate}

For each intermediate timestep $t$ between keyframes $k$ and $k{+}1$ we then optimise offsets to the head rotation, the jaw pose $\Delta\boldsymbol{\theta}_{\text{jaw}}$ and the expression $\boldsymbol{\psi}$, together with the eye pose, to align the projected FLAME landmarks with the event-tracked observations:
\begin{equation}\label{eq:inter_loss}
\begin{split}
  \mathcal{L}_{\text{inter}} ={}& \lambda_{\text{lmk}}\,\|\hat{\mathbf{l}} - \mathbf{l}_{\text{ev}}\|_1 + \lambda_{\text{eyes}}\,\|\hat{\mathbf{l}}_{\text{eyes}} - \mathbf{l}_{\text{eyes}}\|_1 + \mathcal{L}_{\text{reg}} \\
  & + \lambda_{\text{jaw}}\,\|\Delta\boldsymbol{\theta}_{\text{jaw}}^{\,yz}\|_2^2 + \lambda_{\text{cm}}\,\mathcal{L}_{\text{cm}},
\end{split}
\end{equation}
where $\hat{\mathbf{l}}$ denotes projected FLAME landmarks (jawline excluded due to poor ETAP tracking at texture-less contours), $\mathbf{l}_{\text{ev}}$ are the event-tracked observations at time $t$, $\hat{\mathbf{l}}_{\text{eyes}}$ and $\mathbf{l}_{\text{eyes}}$ are the projected and tracked iris points, $\mathcal{L}_{\text{reg}}$ penalises expression magnitude and the pose offsets, and $\mathcal{L}_{\text{cm}}$ is an optional contrast maximisation term.  The parameters are initialised by interpolating the two keyframe fits, and the camera is interpolated between the keyframes and not optimised.  The term weighted by $\lambda_{\text{jaw}}$ is a prior on the two sideways components of the jaw offset: a human jaw mostly opens and closes, and without the prior the optimiser can explain tracking error at the mouth by twisting the jaw sideways during fast head rotation.

\subsection{Contrast Maximisation Loss}
\label{sec:cm}

\begin{figure}[t]
  \centering
  \includegraphics[width=\linewidth]{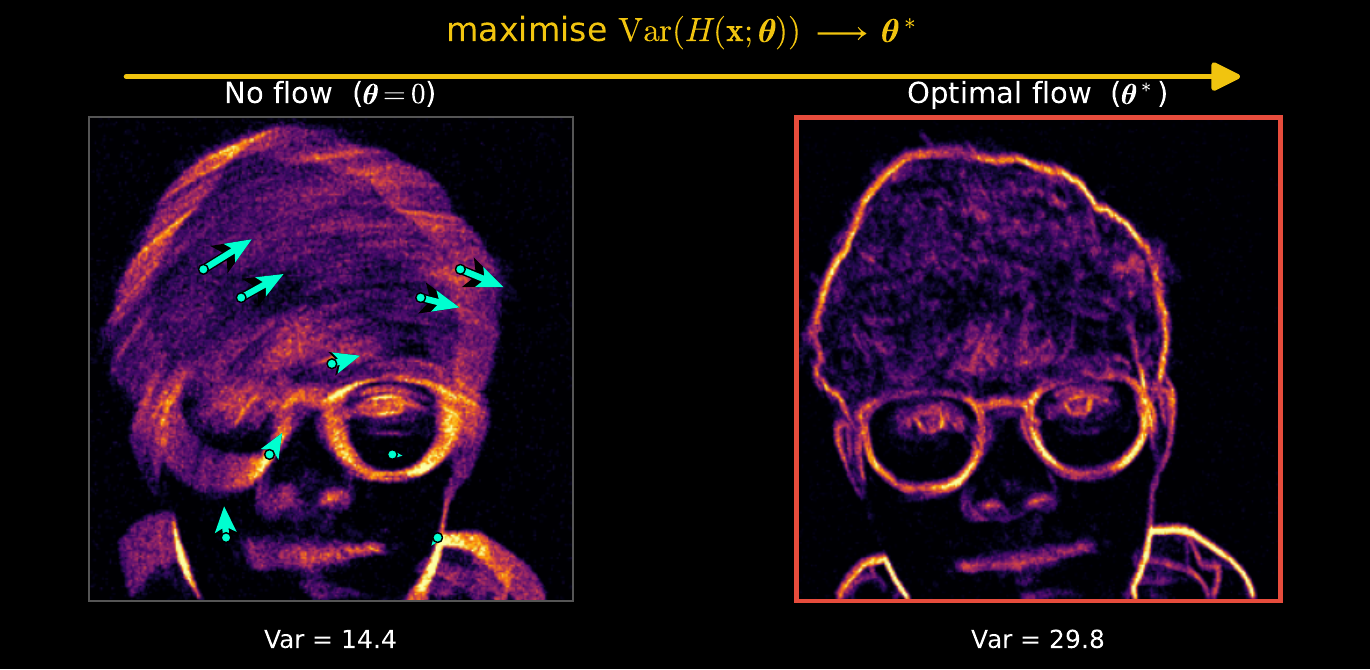}
  \caption{Contrast maximisation illustrated on a face.  Events produced by a moving edge are distributed along the motion path, so without warping the IWE $H(\mathbf{x};\,\mathbf{0})$ is blurred and has low variance (left; the events of one keyframe interval of an eNeRSemble head rotation).  Warping along the motion of the fitted FLAME surface collapses events back onto the underlying structure, raising $\operatorname{Var}(H)$ of Eq.~\ref{eq:cm_obj} (right).  In EHR, $\boldsymbol{\phi}$ is determined by the FLAME expression coefficients $\boldsymbol{\psi}$, turning CM into a self-supervised loss on expression.}
  \label{fig:iwe}
\end{figure}

Contrast maximisation (CM)~\cite{Gallego18cvpr} provides a self-supervised signal from events, requiring no ground-truth labels.  Given a stream of events $\mathcal{E} = \{e_k\}_{k=1}^{N_e}$ with $e_k = (\mathbf{x}_k, t_k, p_k)$, a candidate motion $\boldsymbol{\phi}$ warps each event to a common reference time $t_{\text{ref}}$,
\begin{equation}\label{eq:warp}
  \mathbf{x}'_k = \mathcal{W}(\mathbf{x}_k, t_k;\, \boldsymbol{\phi}),
\end{equation}
and the warped events are accumulated into the Image of Warped Events (IWE) via differentiable bilinear splatting:
\begin{equation}\label{eq:iwe}
  H(\mathbf{x};\, \boldsymbol{\phi}) \;=\; \sum_{k=1}^{N_e} p_k \, \mathcal{B}(\mathbf{x} - \mathbf{x}'_k),
\end{equation}
where $\mathcal{B}$ is a bilinear kernel.  When $\boldsymbol{\phi}$ is correct, events emitted by the same moving edge land on the same pixels and $H$ becomes sharp; when $\boldsymbol{\phi}$ is wrong, events spread along the motion path and $H$ is blurred.  CM turns this into an objective by maximising the contrast of $H$, measured as its variance:
\begin{equation}\label{eq:cm_obj}
\begin{split}
  \boldsymbol{\phi}^{*} &= \arg\max_{\boldsymbol{\phi}} \operatorname{Var}\bigl(H(\mathbf{x};\, \boldsymbol{\phi})\bigr),\\
  \operatorname{Var}(H) &= \tfrac{1}{N_p}\!\sum_{\mathbf{x}} \bigl(H(\mathbf{x}) - \mu_H\bigr)^2.
\end{split}
\end{equation}
Figure~\ref{fig:iwe} illustrates: without compensation, events from each face feature are smeared along the motion path (left); the optimal warp collapses them back onto the underlying structure (right).

\paragraph{Warp from the FLAME mesh.}
Standard CM treats $\boldsymbol{\phi}$ as a free, low-dimensional motion parameter (a global optical flow, a 6-DoF camera motion).  In our setting $\boldsymbol{\phi}$ is instead derived from the FLAME mesh itself: each event's warp is the 3D motion of the mesh surface point on which the event lies.  The event window spans two fitted time steps $t_0$ and $t_1$; the mesh at $t_0$ is fixed, the mesh at $t_1$ is the one being optimised, and in between the mesh is interpolated linearly.  For an event at pixel $\mathbf{x}_k$ and time $t_k$, we rasterise the mesh interpolated to $t_k$, so the event falls on a known triangle.  Barycentric interpolation on that triangle, evaluated on the two meshes, recovers the 3D camera-space positions $\mathbf{P}_0$ and $\mathbf{P}_1(\boldsymbol{\psi})$ of this one surface point at $t_0$ and at $t_1$.  The event is then displaced by the image motion of its surface point between its own time and the reference time $t_{\text{ref}} = t_1$, with the interpolation done in 3D before pinhole projection:
\begin{equation}\label{eq:3d_interp}
\begin{split}
  \mathbf{x}'_k &= \mathbf{x}_k + \pi\bigl(\mathbf{P}(t_{\text{ref}})\bigr) - \pi\bigl(\mathbf{P}(t_k)\bigr),\\
  \mathbf{P}(t) &= \mathbf{P}_0 + \tfrac{t - t_0}{t_1 - t_0}(\mathbf{P}_1 - \mathbf{P}_0),\\
  \pi(\mathbf{P}) &= \bigl(f_x P_x / P_z + c_x,\; f_y P_y / P_z + c_y\bigr)^{\!\top},
\end{split}
\end{equation}
with $\pi$ given by the camera intrinsics $\mathbf{K}$.  Performing the interpolation in 3D before projection---rather than in image space---correctly handles perspective foreshortening and depth variation across the face surface: a frontal nose tip and a receding chin follow different image-space trajectories under the same expression change.  Every step in the chain is differentiable, so gradients of $\operatorname{Var}(H)$ flow back through $\pi$, through the 3D interpolation, and through the FLAME blend shapes to the expression parameters $\boldsymbol{\psi}$, allowing the CM objective to directly update expression.

\paragraph{Loss.}
Events are first mapped into the $256{\times}256$ face-crop frame via a perspective homography and masked to the face region using the rendered mesh.  The CM loss is the negative IWE variance:
\begin{equation}\label{eq:cm_loss}
  \mathcal{L}_{\text{cm}}(\boldsymbol{\psi}) = -w_{\text{cm}} \cdot \operatorname{Var}\bigl(H(\mathbf{x};\, \boldsymbol{\phi}(\boldsymbol{\psi}))\bigr).
\end{equation}
In the configuration of EHR using CM, this term augments Eq.~\ref{eq:inter_loss} alongside landmark supervision.  In the CM-only configuration, landmark terms are removed and CM becomes the sole data-driven signal.  The term is optional; its effect is measured in \S\ref{sec:ablations}.

\subsection{Application to the Body}
\label{sec:body_method}

Nothing in the three steps is specific to the face, and we apply them to the SMPL body model~\cite{SMPL}, which shares the formulation of Eq.~\ref{eq:flame} with 6890 vertices and 24 joints.
\textbf{Keyframes.} Using calibrated camera intrinsics and extrinsics, a frame-based estimator, HMR2.0~\cite{goel2023humans}, predicts the joint rotations $\boldsymbol{\theta}$, the shape $\boldsymbol{\beta}$ and the position $\mathbf{t}$ of the body in the camera from each keyframe.
\textbf{Tracking.} Body joints lie inside the limbs, where few events occur, so in addition to the 24 joints we track 200 surface points, a farthest-point sample of the mesh vertices.
As for the face, the projected points are tracked forward and backward, and the two tracks $\mathbf{l}^{\rightarrow}_i$ and $\mathbf{l}^{\leftarrow}_i$ of point $i$ are blended into $\mathbf{l}_{\text{ev},i}$.
\textbf{Event pass.} Each intermediate pose is the interpolation of the two keyframe poses on $SO(3)$, composed with a rotation offset $\Delta\boldsymbol{\theta}_j$ per joint and a translation offset $\Delta\mathbf{t}$, which minimise
\begin{equation}\label{eq:body_loss}
\begin{split}
  \mathcal{L}_{\text{body}} ={}& \textstyle\sum_i w_i\,\rho\bigl(\|\pi(\mathbf{p}_i) - \mathbf{l}_{\text{ev},i}\|_2\bigr) + \lambda_{r}\,\|\Delta\boldsymbol{\theta}\|_2^2 \\
  & + \lambda_{t}\,\|\Delta\mathbf{t}\|_2^2 + \lambda_{s}\,\|\partial_t^2(\Delta\boldsymbol{\theta}, \Delta\mathbf{t})\|_2^2,
\end{split}
\end{equation}
where $\mathbf{p}_i$ is the posed 3D position of point $i$, $\pi$ the camera projection, $\rho$ the Huber function, and $\partial_t^2$ the second difference over consecutive timestamps.
The weight $w_i = c_i \exp\bigl(-\|\mathbf{l}^{\rightarrow}_i - \mathbf{l}^{\leftarrow}_i\|^2 / 2\tau^2\bigr)$ lowers the influence of a point whose forward and backward tracks disagree, and $c_i$ accounts for the visibility of its seeds: a surface point is seeded only from keyframes in which it faces the camera.

\paragraph{Implementation.}
EHR is implemented in PyTorch with differentiable mesh rasterisation from PyTorch3D~\cite{PyTorch3D}.  FLAME uses 5023 vertices with 300 shape coefficients and 100 expression coefficients; all rendering and event-to-IWE splatting are performed at $256{\times}256$ in the face-crop frame.  All Pass-1 and Pass-2 optimisations use Adam~\cite{Kingma15iclr}.


\section{Experiments}
\label{sec:experiments}

We evaluate EHR's ability to reconstruct high-fidelity facial motion at sub-frame temporal resolutions, focusing particularly on its performance during non-linear and rapid motion. The evaluation is structured as follows:
First, we introduce our multi-modal evaluation datasets, eNeRSemble and EventHead (\mbox{\S\ref{sec:dataset}}), followed by our evaluation metrics and baselines (\mbox{\S\ref{sec:setup}}).
We then analyze 3D mesh accuracy on the multi-view eNeRSemble benchmark (\mbox{\S\ref{sec:nersemble}}), demonstrating EHR's significant error-reduction advantage during fast-motion bursts.
Next, we test the robustness of our approach across increasing temporal strides (\mbox{\S\ref{sec:robustness}}), showing that EHR maintains stable landmark tracking while frame-synthesis methods lose accuracy and stability.
Finally, we examine eye-blink fidelity and mid-interval accuracy (\mbox{\S\ref{sec:landmark}}), confirming that event supervision effectively captures the rapid, sub-frame dynamics missed by standard interpolation.
We close with ablations (\S\ref{sec:ablations}) and with the application of EHR to full-body reconstruction on the EventPointMesh benchmark (\S\ref{sec:body}).


\subsection{Dataset}
\label{sec:dataset}
To address the absence of datasets featuring either real or simulated events for 3D face reconstruction, we introduce and benchmark our approach on two datasets: eNeRSemble and EventHead. eNeRSemble is derived from the established NeRSemble benchmark~\cite{Kirschstein2023nersemble}, while EventHead is an entirely new dataset. Both provide synchronized RGB images and event streams, with the event data simulated from RGB videos using the vid2e framework~\cite{Gehrig20cvpr}.

\subsubsection{eNeRSemble}
The eNeRSemble dataset was built upon the existing NeRSemble benchmark~\cite{Kirschstein2023nersemble}, a multi-view facial dataset whose authors release per-frame FLAME parameters fit by a 16-camera photometric tracker. We utilized the RGB recordings of the five publicly-released subjects performing the rapid \textsc{EXP-1-head} head-shake script and passed these frames through vid2e to generate synchronized event streams~\cite{Gehrig20cvpr}. The eye (\textsc{EXP-2-eyes}) and jaw (\textsc{EXP-8-jaw-1}) scripts of the same subjects are processed in the same way and serve as low-motion controls. Pairing these simulated events with NeRSemble's multi-view fits provides a 3D-consistent ground-truth mesh that no single-view evaluation can match. This constitutes the only face dataset in our evaluation with a true 3D ground truth, offering the cleanest test of what events contribute beyond a strong per-frame fitter.

\subsubsection{EventHead}
EventHead was developed to capture a variety of specific facial dynamics and consists of eight sequences recorded from four participants. The dataset is divided into standard motions (S1--S4, covering speech, smiling, blinking, and jaw movement) and rapid motions (R1--R4, covering fast blinks, rapid head rotation, and quick mouth motions). Similar to eNeRSemble, we captured the standard RGB video of these performances and then applied vid2e to synthesize the accompanying event streams~\cite{Gehrig20cvpr}.

\subsection{Setup}
\label{sec:setup}


\subsubsection{Temporal Super-Resolution and Stride}
Throughout our experiments, we evaluate the capacity for temporal super-resolution using the concept of a keyframe \emph{stride}. Stride serves purely as an evaluation construct: we drop RGB frames from the input at a fixed cadence to simulate a lower frame-rate camera, allowing us to use the ground-truth corresponding to dropped frames to evaluate our intermediate predictions. For example, at a stride of 8, the pipeline only receives every 8th RGB frame as a keyframe---effectively demanding an 8x temporal super-resolution---and must rely entirely on the continuous event stream to reconstruct the intervening motion.

Importantly, while we evaluate at discrete dropped-frame timestamps over complete stride-$S$ intervals to compute metrics, our pipeline is not bound by this discrete grid. Thanks to intermediate fitting (\mbox{\S\ref{sec:intermediate}}), EHR outputs FLAME parameters at any arbitrary sub-frame timestamp. In deployment, the output rate is continuous and limited only by computation, not by the native RGB sampling rate.

\subsubsection{Metrics.}
For 2D landmark accuracy (\S\ref{sec:robustness}--\ref{sec:landmark}) we report the mean distance in pixels between the projected FLAME landmarks and FAN-detected~\cite{Bulat2017} ground truth on the real dropped frames, in a fixed $512{\times}512$ crop, on landmarks 17--67 (the pose-dependent jawline contour 0--16 is excluded); no per-frame alignment is applied, so errors in head position, rotation and scale count.  Eye Aspect Ratio (EAR)~\cite{Soukupova2016} measures blink fidelity.  For 3D mesh accuracy on eNeRSemble (\S\ref{sec:nersemble}) we report the mean vertex distance to the ground-truth mesh in mm.  A monocular method and the multi-view ground truth do not share a world frame, so each predicted trajectory is first aligned to the ground truth with one rigid transform per sequence; this removes constant offsets and keeps every error in the motion.  We also report the error of the vertex acceleration as a measure of temporal stability.

\subsubsection{Baselines.}
\emph{No events} is our optimiser with the event tracks replaced by landmarks interpolated linearly between the two keyframes; keyframe fits and priors are identical, so it isolates the contribution of the events.
\emph{CBMNet} is the frame-interpolation route: CBMNet~\cite{Kim_2023_CVPR} synthesises the hidden frames from the keyframes and the events, and a frame-based tracker runs on every synthesised frame.
The tracker is the one EHR uses on its keyframes, which makes the comparison like for like: SHeaP~\cite{schoneveld2025sheap} on eNeRSemble (\emph{CBMNet + SHeaP}), and SHeaP followed by our keyframe fit on EventHead (\emph{CBMNet + fit}).
We use CBMNet because the more recent EGVD~\cite{zhang2025egvd} and TimeTracker~\cite{liu2025timetracker} do not release weights.
On eNeRSemble we also report SHeaP on \emph{all} real frames, which sees the hidden frames and bounds what any of the methods can reach.

\subsection{3D mesh accuracy on eNeRSemble}
\label{sec:nersemble}
We evaluate the performance of EHR on eNeRSemble as introduced in Sec.~\mbox{\ref{sec:dataset}}. Of the publicly released NeRSemble expression categories, only \textsc{EXP-1-head} contains the rapid sub-frame motion that is the regime of interest.  Scoring every category by the 99th percentile of GT head angular velocity (rad/frame), \textsc{EXP-1-head} averages 0.107 rad/frame across the five subjects while every other category sits below 0.05 rad/frame.  We therefore focus our evaluation on the sequences from \textsc{EXP-1-head} as they represent the most challenging for classical RGB-based 3D face mesh reconstruction, and report the eye and jaw sequences as controls.

\begin{table}[t]
  \centering
  \caption{eNeRSemble head rotation (five subjects) against the keyframe stride.  \emph{Mesh}: vertex error on
  hidden frames (mm).  \emph{Accel.}: acceleration error on all frames (mm/frame$^2$).  The last row sees every
  frame and is a bound.}
  \label{tab:nersemble_stride}
  \setlength{\tabcolsep}{2.4pt}\footnotesize
  \begin{tabular}{l cccc cccc}
    \toprule
    & \multicolumn{4}{c}{Mesh (mm), stride} & \multicolumn{4}{c}{Accel., stride} \\
    \cmidrule(lr){2-5}\cmidrule(lr){6-9}
    Method & 8 & 16 & 24 & 32 & 8 & 16 & 24 & 32 \\
    \midrule
    No events & 6.84 & 14.17 & 24.12 & 29.27 & 1.64 & 1.52 & \textbf{1.38} & \textbf{1.30} \\
    CBMNet + SHeaP & 4.44 & 6.27 & \textbf{8.94} & \textbf{11.18} & 3.73 & 5.39 & 7.65 & 8.85 \\
    EHR (ours) & \textbf{3.84} & \textbf{5.79} & 9.62 & 11.99 & \textbf{1.17} & \textbf{1.36} & 1.72 & 1.79 \\
    \midrule
    \textcolor{gray}{SHeaP, all frames} & 3.69 & 3.71 & 3.71 & 3.74 & 1.88 & 1.87 & 1.87 & 1.88 \\
    \bottomrule
  \end{tabular}
\end{table}

\begin{figure}[t]
  \centering
  \includegraphics[width=\linewidth]{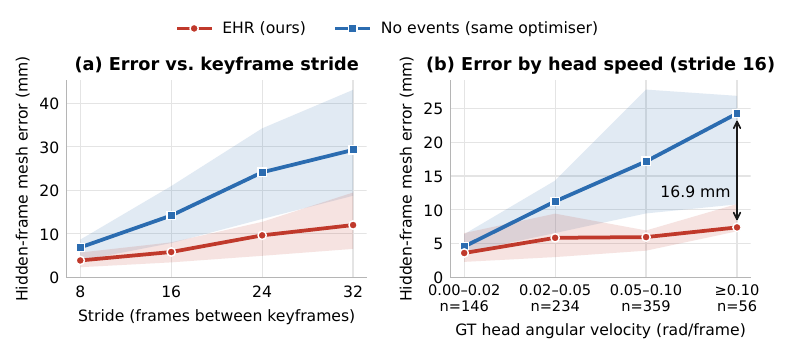}
  \caption{eNeRSemble head rotation, hidden-frame mesh error (mm) of EHR and of the same optimiser without events.  \textbf{(a)}~Against the keyframe stride; bands span the five subjects.  \textbf{(b)}~At stride~16, by ground-truth head angular velocity; the fastest group has 56 frames from three subjects.}
  \label{fig:results_stride}
\end{figure}

\paragraph{Results.}
Table~\ref{tab:nersemble_stride} and Figure~\ref{fig:results_stride} report the head-rotation sequences.
At stride~8, EHR reaches 3.84\,mm on the hidden frames, against 4.44\,mm for CBMNet + SHeaP and 6.84\,mm without events.
This is within 0.15\,mm of SHeaP applied to every real frame (3.69\,mm): seven of every eight frames are never shown to EHR, and it reconstructs them almost as well as a state-of-the-art tracker that sees them.
At stride~16 EHR remains the most accurate (5.79 against 6.27\,mm).
At strides 24 and 32 CBMNet + SHeaP is more accurate by 0.7--0.8\,mm; over such gaps the event tracks drift, and a fresh estimate on a synthesised frame becomes the better source.

EHR is more stable than the interpolation route at every stride.
Its acceleration error is 1.17 at stride~8 and 1.79 at stride~32, against 3.73 and 8.85 for CBMNet + SHeaP, whose independent per-frame estimates jitter increasingly as the synthesised frames degrade.
EHR is also smoother than SHeaP on the real frames (1.88).
The optimiser without events is equally smooth but wrong, with a mesh error between 6.84 and 29.27\,mm.

\paragraph{Where events help.}
\begin{table}[t]
  \centering
  \caption{eNeRSemble: hidden-frame mesh error (mm) per motion type, with and without events.}
  \label{tab:motion_types}
  \setlength{\tabcolsep}{4pt}\footnotesize
  \begin{tabular}{l cc cc cc}
    \toprule
    & \multicolumn{2}{c}{Head rotation} & \multicolumn{2}{c}{Eyes} & \multicolumn{2}{c}{Jaw} \\
    \cmidrule(lr){2-3}\cmidrule(lr){4-5}\cmidrule(lr){6-7}
    Stride & No ev. & EHR & No ev. & EHR & No ev. & EHR \\
    \midrule
    8 & 6.84 & \textbf{3.84} & \textbf{2.25} & 2.28 & \textbf{2.36} & 2.38 \\
    16 & 14.17 & \textbf{5.79} & \textbf{2.49} & 2.57 & 2.78 & \textbf{2.68} \\
    24 & 24.12 & \textbf{9.62} & \textbf{2.82} & 2.87 & \textbf{3.00} & 3.16 \\
    32 & 29.27 & \textbf{11.99} & \textbf{3.10} & 3.30 & \textbf{3.47} & 3.57 \\
    \bottomrule
  \end{tabular}
\end{table}

Table~\ref{tab:motion_types} separates the three motion types.
On head rotation the events reduce the error by 3\,mm at stride~8 and by 17\,mm at stride~32.
On the eye and jaw sequences the face barely moves between keyframes, linear interpolation of the landmarks is already close to the ground truth, and the two variants agree to within 0.2\,mm.
The events contribute in proportion to the motion between keyframes, and leave the reconstruction unchanged where there is none.

\subsection{Robustness Across Strides on EventHead}
\label{sec:robustness}

A primary design goal of EHR is stability as the temporal super-resolution factor grows.

\begin{table}[t]
  \centering
  \caption{EventHead: landmark error on hidden frames (px).  Top: per sequence at stride~8.  Bottom: mean of the
  eight sequences per stride.}
  \label{tab:real}
  \setlength{\tabcolsep}{5pt}\footnotesize
  \begin{tabular}{l ccc}
    \toprule
    & No events & CBMNet + fit & EHR (ours) \\
    \midrule
    S1 (speech) & 7.70 & 8.19 & \textbf{7.25} \\
    S2 (smile) & 8.60 & 9.36 & \textbf{8.01} \\
    S3 (blink) & 7.46 & 8.20 & \textbf{7.32} \\
    S4 (jaw) & 7.04 & 7.57 & \textbf{6.90} \\
    R1 (fast blink) & \textbf{7.99} & 8.96 & 8.20 \\
    R2 (fast head rot.) & 44.42 & 20.50 & \textbf{10.26} \\
    R3 (fast mouth, diag.) & \textbf{9.64} & 10.73 & 9.67 \\
    R4 (fast mouth, vert.) & 10.93 & 11.84 & \textbf{8.68} \\
    \midrule
    Mean, stride 8 & 12.97 & 10.67 & \textbf{8.29} \\
    Mean, stride 16 & 20.12 & 14.78 & \textbf{12.73} \\
    Mean, stride 24 & 19.20 & 16.42 & \textbf{12.12} \\
    Mean, stride 32 & 20.25 & 19.52 & \textbf{13.93} \\
    \bottomrule
  \end{tabular}
\end{table}

Table~\ref{tab:real} reports the eight EventHead sequences.
At stride~8, EHR has a lower error than CBMNet + fit on all eight sequences, with a mean of 8.29\,px against 10.67\,px, and 12.97\,px without events.
The largest difference is on fast head rotation (R2): 10.26\,px for EHR, 20.50\,px for CBMNet + fit and 44.42\,px without events (Figure~\ref{fig:teaser}b).
On fast blinks (R1) and fast diagonal mouth motion (R3), EHR and the optimiser without events agree to within 0.25\,px, as on the low-motion sequences of eNeRSemble.
On captured video the advantage over frame interpolation holds at every stride: the mean error of EHR is the lowest throughout (13.93 against 19.52\,px at stride~32), and EHR is better than CBMNet + fit on eight, eight, seven and six of the eight sequences at strides 8, 16, 24 and 32.

\begin{table}[t]
  \centering
  \caption{NME and failure rate (FR) by keyframe stride on sequences (S1--S4) from EventHead.  TimeLens degrades sharply as synthesised intermediates lose structural coherence; EHR's NME is near-flat and its failure rate stays below 1\% across all strides.  NME is the landmark error divided by the interocular distance; failure threshold: NME $>$ 0.15.}
  \label{tab:stride_sweep}
  \setlength{\tabcolsep}{4pt}\small
  \begin{tabular}{c cc cc}
    \toprule
    & \multicolumn{2}{c}{TimeLens~\cite{TimeLens}} & \multicolumn{2}{c}{EHR (ours)} \\
    \cmidrule(lr){2-3} \cmidrule(lr){4-5}
    Stride & NME $\downarrow$ & FR (\%) $\downarrow$ & NME $\downarrow$ & FR (\%) $\downarrow$ \\
    \midrule
    2 & \textbf{0.040} & 10.9 & 0.050 & \textbf{0.0} \\
    4 & 0.091 & 39.5 & \textbf{0.052} & \textbf{0.0} \\
    8 & 0.143 & 52.1 & \textbf{0.055} & \textbf{0.6} \\
    \bottomrule
  \end{tabular}
\end{table}

\paragraph{TimeLens.}
Table~\ref{tab:stride_sweep} reports NME and failure rate (NME~$>$~0.15) across keyframe strides 2, 4, and 8 on the standard sequences (S1--S4), comparing EHR against per-frame DECA fitting on TimeLens-interpolated frames.
TimeLens degrades sharply with stride: NME grows from 0.040 at stride~2 to 0.143 at stride~8, and failure rate climbs from 11\% to 52\% as synthesised intermediates lose the structural coherence required by face detectors.
EHR's NME, by contrast, is near-constant (0.050 to 0.055) and its failure rate stays below 1\% at every stride.

\subsection{Eye-blink Fidelity and Mid-interval Accuracy on EventHead}
\label{sec:landmark}
\begin{figure}[t]
  \centering
  \includegraphics[width=\linewidth]{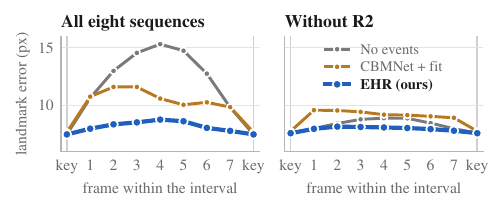}\\[2pt]
{\setlength{\tabcolsep}{3.2pt}\footnotesize
  \begin{tabular}{l c ccccccc}
    \toprule
    Frame & key & 1 & 2 & 3 & 4 & 5 & 6 & 7 \\
    \midrule
    No events & 7.47 & 10.64 & 12.99 & 14.55 & 15.32 & 14.74 & 12.75 & 9.82 \\
    CBMNet + fit & 7.66 & 10.75 & 11.59 & 11.59 & 10.59 & 10.05 & 10.26 & 9.84 \\
    EHR (ours) & 7.47 & \textbf{7.97} & \textbf{8.34} & \textbf{8.52} & \textbf{8.76} & \textbf{8.61} & \textbf{8.04} & \textbf{7.78} \\
    \bottomrule
  \end{tabular}}

  \caption{EventHead, stride 8: landmark error (px) against the position of the frame between two keyframes, for all sequences (left, and table) and without the fast head rotation R2 (right).}
  \label{fig:position}
\end{figure}

On the two blink sequences (S3, R1), mean-centered EAR MAE (Table~\ref{tab:supp_blink}, \S\ref{sec:supp}) shows EHR beats the optimiser without events in all eight combinations of sequence and stride, and beats CBMNet + fit in six of the eight (including rapid blinks at strides 16--32, where frame synthesis degrades sharply).  On fast blinks (R1) and fast diagonal mouth motion (R3) the landmark error of EHR and of the optimiser without events agree to within 0.25\,px (Table~\ref{tab:real}).

These results define the regime where event supervision earns its place: keyframe-to-keyframe motion that is non-linear in time.  On strictly linear inter-keyframe dynamics, parameter interpolation already reaches near-ground-truth accuracy and EHR does not improve on it, confirming the central claim that events contribute information frame-domain interpolation cannot recover.

Figure~\ref{fig:position} breaks down FAN error at stride~8 by position within the keyframe interval.
\textbf{EHR achieves the lowest error at every single hidden position}, with 8.76\,px at the interval centre compared to 10.59\,px for CBMNet + fit and 15.32\,px without events.
The optimiser without events matches EHR on the keyframes (7.47\,px) but degrades toward the interval centre, where its error doubles.
EHR's error profile is notably flat across the interval, while that of interpolation grows with distance from the nearest keyframe.
Most of the gap is due to R2; on the other seven sequences EHR is still the most accurate at every position, by up to 0.8\,px over the optimiser without events.

\subsection{Ablations}
\label{sec:ablations}

\paragraph{Components of the event pass.}
The event tracks are the essential component (Table~\ref{tab:ablation}, \S\ref{sec:supp}): removing them raises the error from 8.29 to 12.97\,px on EventHead and from 3.84 to 6.84\,mm on eNeRSemble at stride~8.
The prior on sideways jaw rotation (Eq.~\ref{eq:inter_loss}) changes the mean errors by at most 0.7\,px and 0.2\,mm; its purpose is qualitative, as it removes a sideways twist of the jaw that otherwise appears during fast head rotation.
Eyelid accuracy, the sensitivity to the landmark detector and run times are reported in \S\ref{sec:supp}.

\paragraph{Events alone.}
We retrain EventPointMesh~\cite{hori2024eventpointmesh}, an events-only mesh regressor, to predict FLAME parameters on eNeRSemble, on other sequences of the test subjects.
Without keyframes it does not follow head rotation: its aligned mesh error on the head-rotation sequences is 36.0\,mm, close to that of a static neutral face (38.5\,mm), against 3.8\,mm for EHR.
On the eye and jaw sequences EHR is also more accurate (2.3 and 2.4\,mm against 3.8 and 4.0\,mm).

\subsection{Body Tracking on EventPointMesh}
\label{sec:body}

\paragraph{Benchmark.}
The dataset of EventPointMesh~\cite{hori2024eventpointmesh} contains recordings of three subjects with two DAVIS346 cameras, which deliver real events and greyscale frames, and SMPL ground truth from optical motion capture at 120\,fps.
The frame rate is about 19\,fps in normally lit takes and about 5\,fps in dark takes, where the exposure is long.
We use the authors' split, and report on its test set of nine takes in two views (37\,200 frames, frame-weighted following~\cite{hori2024eventpointmesh}) with their metrics: MPJPE, MPJPE after pelvis alignment (PEL) and after Procrustes alignment (PA), the per-vertex error (PVE), and PCKh@0.5.
Unlike the face datasets, no events are simulated in this experiment.
EventPointMesh is scored from its released predictions, which reproduce the published numbers to within 0.6\,mm.

\paragraph{Setup.}
We apply the method of \S\ref{sec:body_method}.
The keyframe estimator, HMR2.0, and the point tracker are fine-tuned on the training split of the benchmark, as EventPointMesh is trained on it; the tracker is supervised with the projected motion-capture bodies.
Across all our rows, the person is localised from the events without a detector, camera intrinsics and extrinsics are calibrated solely on training takes, and hyperparameters were fixed on training takes prior to test evaluation.

\begin{table}[t]
  \centering
  \caption{EventPointMesh test set.  \emph{Frame rate}: every camera frame.  \emph{120\,fps}: every motion-capture sample,
  filled by SO(3) interpolation between keyframes $S$ frames apart (no inter-keyframe event pass; person cropped from events);
  EventPointMesh as reported in~\cite{hori2024eventpointmesh}.  Errors in mm, PCKh@0.5 in \%.}
  \label{tab:body_rate}
  \setlength{\tabcolsep}{3.2pt}\footnotesize
  \begin{tabular}{l ccccc}
    \toprule
    Method & MPJPE & PEL & PA & PVE & PCKh \\
    \midrule
    \multicolumn{6}{l}{\emph{Frame rate}} \\
    EventPointMesh & 110.5 & 85.4 & 60.3 & 71.8 & 70.9 \\
    EHR (every frame) & \textbf{64.4} & \textbf{41.3} & \textbf{34.0} & \textbf{40.5} & \textbf{90.9} \\
    \midrule
    \multicolumn{6}{l}{\emph{120\,fps}} \\
    EventPointMesh & 160.6 & 129.3 & 90.6 & 105.6 & 54.8 \\
    Keyframes + interp., $S{=}1$ & \textbf{72.6} & \textbf{47.8} & \textbf{40.2} & \textbf{48.8} & \textbf{87.5} \\
    Keyframes + interp., $S{=}2$ & 78.1 & 53.1 & 45.0 & 54.1 & 85.2 \\
    Keyframes + interp., $S{=}4$ & 95.2 & 67.0 & 56.3 & 66.7 & 79.8 \\
    \bottomrule
  \end{tabular}
\end{table}

\paragraph{Frame rate and 120\,fps.}
Table~\ref{tab:body_rate} compares the two methods when every frame is available.
At frame rate our reconstruction has a PA-MPJPE of 34.0\,mm against 60.3\,mm for EventPointMesh, and is more accurate on every metric, in the light and in the dark takes, and on each of the 18 take-views.

\begin{table}[t]
  \centering
  \caption{Hidden frames on the EventPointMesh test set, keyframes $S$ frames apart.  \emph{No events}: keyframe poses
  interpolated without inter-keyframe event tracking (keyframes are localised from events in all our rows).  Errors in mm.}
  \label{tab:body_hidden}
  \setlength{\tabcolsep}{3.6pt}\footnotesize
  \begin{tabular}{l cccc}
    \toprule
    Method & MPJPE & PEL & PA & PVE \\
    \midrule
    \multicolumn{5}{l}{\emph{Light, $S{=}8$ (0.41\,s)}} \\
    EventPointMesh & 106.5 & 83.7 & 58.9 & 70.0 \\
    No events & 88.6 & 65.2 & 56.7 & 64.5 \\
    EHR (ours) & \textbf{73.6} & \textbf{57.2} & \textbf{48.0} & \textbf{56.1} \\
    \midrule
    \multicolumn{5}{l}{\emph{Light, $S{=}16$ (0.83\,s)}} \\
    EventPointMesh & 106.5 & \textbf{83.8} & \textbf{58.9} & \textbf{70.0} \\
    No events & 139.3 & 104.3 & 85.5 & 96.2 \\
    EHR (ours) & \textbf{103.2} & 84.4 & 70.2 & 81.8 \\
    \midrule
    \multicolumn{5}{l}{\emph{Dark, $S{=}2$ (0.44\,s)}} \\
    EventPointMesh & 150.1 & 103.0 & 74.3 & 89.8 \\
    No events & 112.3 & 78.7 & 68.6 & 82.2 \\
    EHR (ours) & \textbf{104.3} & \textbf{76.5} & \textbf{66.6} & \textbf{80.4} \\
    \midrule
    \multicolumn{5}{l}{\emph{Dark, $S{=}4$ (0.87\,s)}} \\
    EventPointMesh & 150.6 & 103.3 & \textbf{74.3} & \textbf{89.8} \\
    No events & 140.0 & 99.9 & 83.4 & 98.8 \\
    EHR (ours) & \textbf{120.4} & \textbf{92.4} & 78.1 & 94.1 \\
    \bottomrule
  \end{tabular}
\end{table}

\begin{figure}[t]
  \centering
  \includegraphics[width=0.76\linewidth]{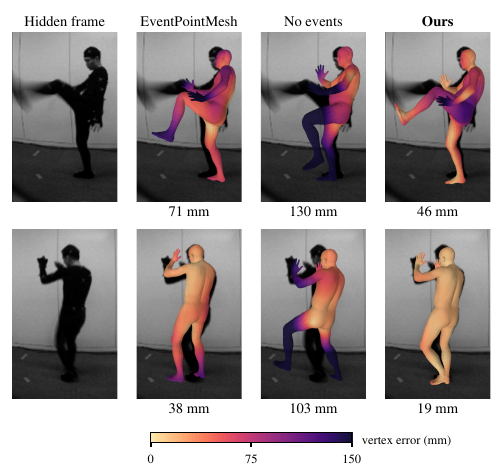}
  \caption{Hidden frames of a kickboxing take, midway between keyframes 0.41\,s apart.  Colour: vertex error after Procrustes alignment; number: PA-MPJPE of the frame.  Shown are the two frames where the events change the result most.}
  \label{fig:body_qual}
\end{figure}

\paragraph{Hidden frames.}
Table~\ref{tab:body_hidden} and Figure~\ref{fig:body_qual} repeat the protocol of the face experiments: keyframes are $S$ frames apart, and the frames in between are hidden.
In the light takes, the events reduce the PA-MPJPE of the hidden frames from 56.7 to 48.0\,mm with keyframes 0.41\,s apart, and from 85.5 to 70.2\,mm at 0.83\,s; the unaligned MPJPE falls by 15 and 36\,mm.
At 0.41\,s our reconstruction of frames it never sees is more accurate than EventPointMesh, which processes the events of every frame, on all four metrics and on every take-view; at 0.83\,s EventPointMesh is the more accurate after alignment.
In the dark takes the frames are 0.22\,s apart; the events reduce the error from 68.6 to 66.6\,mm with keyframes 0.44\,s apart, below the 74.3\,mm of EventPointMesh, and from 83.4 to 78.1\,mm at 0.87\,s.
The events improve on interpolation on all 36 combinations of take-view and keyframe gap.
With the released tracker they give 51.6\,mm (light, 0.41\,s) and no gain in the dark.

\section{Discussion and Conclusion}
\label{sec:conclusion}

Across our face experiments, event supervision contributes wherever frame-domain interpolation cannot---fast head motion, sub-frame eyelid dynamics, and the mid-interval region farthest from any keyframe.
EHR, the first pipeline combining event cameras with the FLAME 3D morphable face model, propagates landmarks through events via a neural point tracker and runs a two-pass FLAME optimisation that recovers 3D meshes at $8{\times}$ temporal super-resolution with a hidden-frame mesh error of 3.84\,mm---compared to 4.44\,mm for CBMNet-based frame interpolation and 6.84\,mm without events.
EHR achieves the lowest landmark error at \emph{every} position within the keyframe interval (Figure~\ref{fig:position}), reducing error by 43\% over linear interpolation at the interval midpoint where interpolation is hardest; adding the contrast maximisation loss derived from FLAME mesh flow leaves the error within 0.2\,px.
On eNeRSemble, where multi-view photometric ground truth lets us measure 3D mesh accuracy directly, EHR recovers the sub-frame motion that frame-interpolation pipelines miss: against a baseline that shares EHR's iterative FLAME fitter exactly and differs only in the absence of events, the 3D mesh-error gap grows with keyframe stride, from 3\,mm at stride~8 to 17\,mm at stride~32, and vanishes on the low-motion eye and jaw sequences---exactly the regime events were designed to address.
EHR carries over directly from FLAME to SMPL: on the EventPointMesh benchmark it improves on the events-only state of the art, on recordings from a real event camera.

\paragraph{Limitations.}
EHR is validated on real events: the body experiment uses recordings from DAVIS346 event cameras, so keyframe fitting, event point tracking and the event pass all run on real sensor data there.  Only the face evaluation uses events simulated by vid2e~\cite{Gehrig20cvpr} from RGB video, because no face dataset with real events and 3D ground truth exists.
On eNeRSemble the gain is confined to the high-motion \textsc{EXP-1-head} category, screened by per-frame head-velocity (\S\ref{sec:nersemble}); on slower expression categories all interpolation methods converge and the contribution of events is not distinguishable from interpolation noise (Table~\ref{tab:motion_types}).
On the captured 8-sequence dataset, ground truth is FAN-detected single-view 2D landmarks rather than 3D mesh, so the EventHead numbers measure 2D landmark agreement rather than direct 3D fidelity; the eNeRSemble experiment complements this with multi-view 3D supervision but on a smaller subject set.
EHR's contribution is most pronounced where standard pipelines fail, non-linear, rapid motion, and is least visible on strictly linear inter-keyframe dynamics, where parameter interpolation is already close to the ground truth.
The event pass is bounded by its point tracks, which drift over long gaps: at strides 24 and 32 on eNeRSemble, frame interpolation is more accurate by 0.7--0.8\,mm.

\paragraph{Future work.}
Recording faces with a real event camera, as is already done for the body experiment, is the most important next step.
Extending the dataset to more subjects, expressions, and in-the-wild conditions would strengthen generalisability claims.
The contrast maximisation signal, which requires no landmark supervision, could be explored as a self-supervised loss for settings where landmark detection is unreliable (\eg extreme poses or low-light).

{
    \small

}

\clearpage
\maketitlesupplementary
\appendix
\section{Additional Analyses on EventHead}
\label{sec:supp}

\paragraph{Eyelid motion.}
Table~\ref{tab:supp_blink} scores eyelid motion on the two blink sequences (S3, R1) via mean-centered EAR MAE against MediaPipe on the real frame (removing the static per-sequence FLAME--MediaPipe open-eye offset; Pass-1-only baselines include SHeaP's native eyelid blendshapes).
EHR outperforms no-events on all 8/8 combinations and outperforms CBMNet + fit on 6/8, retaining blink fidelity on rapid blinks (R1) at strides 16--32 where frame synthesis degrades sharply.

\paragraph{Keyframe landmark detector.}
Table~\ref{tab:supp_detector} replaces MediaPipe with FAN and dlib on S1--S4 (stride~8): mean hidden-frame error changes by at most 0.4\,px.

\paragraph{Run time.}
Table~\ref{tab:supp_compute} breaks down run time on S1 (119 frames, 3.9\,s, stride~8): EHR is offline, taking 21 minutes on one GPU (12 minutes for photometric keyframe fitting, 3 minutes for the event pass).

\paragraph{Components of the event pass.}
Table~\ref{tab:ablation} ablates the event pass.
A stronger prior towards the interpolated head rotation and smoothing of the fitted trajectory help on eNeRSemble at stride~16 but remove real motion on the fast EventHead sequences, and are not used.
The contrast term (\S\ref{sec:cm}) is evaluated in a rigid form: it adjusts the head rotation only, is active in keyframe intervals whose head rotation exceeds $1^\circ$ per frame, and is run forwards from the first and backwards from the second keyframe, the two results being blended.
It helps on the fast head rotation: on R2 at stride~8 the hidden-frame error falls from 10.26 to 8.49\,px, which lowers the EventHead mean from 8.29 to 8.07\,px, while the other seven sequences are unchanged.
It does not help at stride~16 or on eNeRSemble (Table~\ref{tab:ablation}).

\begin{table}[t]
  \centering
  \caption{Ablation of the event pass: hidden-frame error on EventHead (px) and on eNeRSemble head rotation (mm).
  Indented rows change one thing; all but the first and the contrast term are applied to the method without the jaw prior; the contrast term is added to the full method.  ``--'': not run.}
  \label{tab:ablation}
  \setlength{\tabcolsep}{4pt}\footnotesize
  \begin{tabular}{l cc cc}
    \toprule
    & \multicolumn{2}{c}{EventHead (px)} & \multicolumn{2}{c}{eNeRSemble (mm)} \\
    \cmidrule(lr){2-3}\cmidrule(lr){4-5}
    Variant & s8 & s16 & s8 & s16 \\
    \midrule
    No events & 12.97 & 20.12 & 6.84 & 14.17 \\
    \midrule
    EHR (ours) & 8.29 & 12.73 & 3.84 & 5.79 \\
    \quad without the jaw prior & 8.38 & 12.08 & 3.84 & 6.00 \\
    \quad + B-spline track smoothing & 8.48 & 13.04 & -- & -- \\
    \quad + rigid contrast maximisation & 8.07 & 12.88 & 4.17 & 6.77 \\
    \quad + rigid prior $\times 300$ & 8.61 & 12.55 & 3.87 & 5.82 \\
    \quad + trajectory smoothing & 10.85 & 15.45 & 4.12 & 5.71 \\
    \quad 12 event slices per frame & -- & -- & 3.91 & 6.11 \\
    \bottomrule
  \end{tabular}
\end{table}

\begin{table}[t]
  \centering
  \caption{Eyelid motion on the two blink sequences of EventHead: mean-centered MAE of the eye aspect ratio on hidden frames against MediaPipe on the real frame (per-sequence mean subtracted to remove the static FLAME--MediaPipe landmark offset).  \emph{Every frame}: the keyframe fitter (with SHeaP eyelid blendshapes) applied to every real frame, for reference.}
  \label{tab:supp_blink}
  \setlength{\tabcolsep}{2.4pt}\footnotesize
  \begin{tabular}{l c cccc}
    \toprule
    Sequence & $S$ & No ev. & CBMNet+fit & EHR (ours) & \textcolor{gray}{Every fr.} \\
    \midrule
    S3 (blink) & 8 & 0.042 & 0.038 & \textbf{0.037} & \textcolor{gray}{0.028} \\
     & 16 & 0.044 & 0.040 & \textbf{0.036} & \textcolor{gray}{0.027} \\
     & 24 & 0.044 & 0.045 & \textbf{0.041} & \textcolor{gray}{0.026} \\
     & 32 & 0.045 & \textbf{0.038} & 0.041 & \textcolor{gray}{0.027} \\
    \midrule
    R1 (fast blink) & 8 & 0.078 & \textbf{0.052} & 0.060 & \textcolor{gray}{0.020} \\
     & 16 & 0.077 & 0.073 & \textbf{0.065} & \textcolor{gray}{0.020} \\
     & 24 & 0.080 & 0.092 & \textbf{0.071} & \textcolor{gray}{0.019} \\
     & 32 & 0.079 & 0.101 & \textbf{0.067} & \textcolor{gray}{0.019} \\
    \bottomrule
  \end{tabular}
\end{table}

\begin{table}[t]
  \centering
  \caption{Keyframe landmark detector on EventHead S1--S4, stride 8: hidden-frame landmark error (px).  The detector supplies the keyframe landmarks and the seeds of the event tracks; the eye term is disabled in all three columns, since FAN and dlib provide no iris points.}
  \label{tab:supp_detector}
  \setlength{\tabcolsep}{6pt}\footnotesize
  \begin{tabular}{l ccc}
    \toprule
    Sequence & MediaPipe & FAN$^{\dagger}$ & dlib \\
    \midrule
    S1 (speech) & 7.27 & 7.55 & 7.72 \\
    S2 (smile) & 7.90 & 7.77 & 7.73 \\
    S3 (blink) & 7.22 & 7.85 & 7.56 \\
    S4 (jaw) & 6.78 & 7.50 & 7.04 \\
    \midrule
    Mean & 7.29 & 7.67 & 7.51 \\
    \bottomrule
  \end{tabular}
  \\[2pt] {\footnotesize $^{\dagger}$FAN also provides the reference landmarks of the evaluation.}
\end{table}

\begin{table}[H]
  \centering
  \caption{Run time of EHR on one EventHead sequence (S1, 119 frames, 3.9\,s of video, stride 8) on one GPU.  EHR is an offline method.}
  \label{tab:supp_compute}
  \setlength{\tabcolsep}{4pt}\footnotesize
  \begin{tabular}{l r}
    \toprule
    Stage & Time (s) \\
    \midrule
    Keyframe regressor (SHeaP, all frames) & 11 \\
    Event tracking (ETAP) & 198 \\
    Keyframe fitting (16 keyframes) & 732 \\
    Event pass (105 intermediate fits) & 199 \\
    Loading, matting and output & 110 \\
    \midrule
    Total & 1250 \\
    \bottomrule
  \end{tabular}
\end{table}


\begin{thebibliography}{36}
\providecommand{\natexlab}[1]{#1}
\providecommand{\url}[1]{\texttt{#1}}
\expandafter\ifx\csname urlstyle\endcsname\relax
  \providecommand{\doi}[1]{doi: #1}\else
  \providecommand{\doi}{doi: \begingroup \urlstyle{rm}\Url}\fi

\bibitem[Beeler et~al.(2011)Beeler, Hahn, Bradley, Bickel, Beardsley, Gotsman,
  Sumner, and Gross]{Beeler2011Medusa}
Thabo Beeler, Fabian Hahn, Derek Bradley, Bernd Bickel, Paul Beardsley, Craig
  Gotsman, Robert~W. Sumner, and Markus Gross.
\newblock High-quality passive facial performance capture using anchor frames.
\newblock \emph{ACM Transactions on Graphics (Proceedings of SIGGRAPH)},
  30\penalty0 (4):\penalty0 75:1--75:10, 2011.

\bibitem[Blanz and Vetter(1999)]{BlanzVetter1999}
Volker Blanz and Thomas Vetter.
\newblock A morphable model for the synthesis of {3D} faces.
\newblock In \emph{Proceedings of the 26th Annual Conference on Computer
  Graphics and Interactive Techniques (SIGGRAPH)}, pages 187--194. ACM
  Press/Addison-Wesley, 1999.

\bibitem[Bulat and Tzimiropoulos(2017)]{Bulat2017}
Adrian Bulat and Georgios Tzimiropoulos.
\newblock How far are we from solving the {2D} \& {3D} face alignment problem?
  (and a dataset of 230,000 {3D} facial landmarks).
\newblock In \emph{Proceedings of the IEEE International Conference on Computer
  Vision (ICCV)}, pages 1021--1030, 2017.

\bibitem[Chen et~al.(2025)Chen, Feng, Cai, Wang, Burner, Yuan, Ferm{\"u}ller,
  Metzler, and Aloimonos]{chen2025repurposing}
Jingxi Chen, Brandon~Y. Feng, Haoming Cai, Tianfu Wang, Levi Burner, Dehao
  Yuan, Cornelia Ferm{\"u}ller, Christopher~A. Metzler, and Yiannis Aloimonos.
\newblock Repurposing pre-trained video diffusion models for event-based video
  interpolation.
\newblock In \emph{Proceedings of the Computer Vision and Pattern Recognition
  Conference}, 2025.

\bibitem[Deng et~al.(2019)Deng, Guo, Xue, and Zafeiriou]{ArcFace}
Jiankang Deng, Jia Guo, Niannan Xue, and Stefanos Zafeiriou.
\newblock {ArcFace}: Additive angular margin loss for deep face recognition.
\newblock In \emph{Proceedings of the IEEE/CVF Conference on Computer Vision
  and Pattern Recognition (CVPR)}, pages 4690--4699, 2019.

\bibitem[Feng et~al.(2021)Feng, Feng, Black, and Bolkart]{DECA}
Yao Feng, Haiwen Feng, Michael~J. Black, and Timo Bolkart.
\newblock Learning an animatable detailed {3D} face model from in-the-wild
  images.
\newblock \emph{ACM Transactions on Graphics (ToG), Proc. SIGGRAPH},
  40\penalty0 (4):\penalty0 88:1--88:13, 2021.

\bibitem[Gallego et~al.(2018)Gallego, Rebecq, and Scaramuzza]{Gallego18cvpr}
Guillermo Gallego, Henri Rebecq, and Davide Scaramuzza.
\newblock A unifying contrast maximization framework for event cameras, with
  applications to motion, depth, and optical flow estimation.
\newblock In \emph{{IEEE} Conf. Comput. Vis. Pattern Recog. (CVPR)}, pages
  3867--3876, 2018.

\bibitem[Gallego et~al.(2020)Gallego, Delbruck, Orchard, Bartolozzi, Taba,
  Censi, Leutenegger, Davison, Conradt, Daniilidis, and
  Scaramuzza]{Gallego20pami}
Guillermo Gallego, Tobi Delbruck, Garrick Orchard, Chiara Bartolozzi, Brian
  Taba, Andrea Censi, Stefan Leutenegger, Andrew Davison, J{\"o}rg Conradt,
  Kostas Daniilidis, and Davide Scaramuzza.
\newblock Event-based vision: A survey.
\newblock \emph{{IEEE} Trans. Pattern Anal. Mach. Intell.}, 2020.

\bibitem[Gehrig et~al.(2020)Gehrig, Gehrig, Hidalgo-Carri\'o, and
  Scaramuzza]{Gehrig20cvpr}
Daniel Gehrig, Mathias Gehrig, Javier Hidalgo-Carri\'o, and Davide Scaramuzza.
\newblock {V}ideo to {E}vents: Recycling video datasets for event cameras.
\newblock In \emph{{IEEE} Conf. Comput. Vis. Pattern Recog. (CVPR)}, 2020.

\bibitem[Goel et~al.(2023)Goel, Pavlakos, Rajasegaran, Kanazawa, and
  Malik]{goel2023humans}
Shubham Goel, Georgios Pavlakos, Jathushan Rajasegaran, Angjoo Kanazawa, and
  Jitendra Malik.
\newblock Humans in 4d: Reconstructing and tracking humans with transformers.
\newblock In \emph{2023 IEEE/CVF International Conference on Computer Vision
  (ICCV)}, pages 14737--14748, 2023.

\bibitem[Hamann et~al.(2024)Hamann, Wang, Asmanis, Chaney, Gallego, and
  Daniilidis]{hamann2024motionprior}
Friedhelm Hamann, Ziyun Wang, Ioannis Asmanis, Kenneth Chaney, Guillermo
  Gallego, and Kostas Daniilidis.
\newblock Motion-prior contrast maximization for dense continuous-time motion
  estimation.
\newblock In \emph{European Conference on Computer Vision (ECCV)}, 2024.

\bibitem[Hamann et~al.(2025)Hamann, Gehrig, Febryanto, Daniilidis, and
  Gallego]{ETAP}
Friedhelm Hamann, Daniel Gehrig, Filbert Febryanto, Kostas Daniilidis, and
  Guillermo Gallego.
\newblock Etap: Event-based tracking of any point.
\newblock In \emph{Proceedings of the Computer Vision and Pattern Recognition
  Conference}, pages 27186--27196, 2025.

\bibitem[Hori et~al.(2025)Hori, Isogawa, Mikami, and
  Saito]{hori2024eventpointmesh}
Ryosuke Hori, Mariko Isogawa, Dan Mikami, and Hideo Saito.
\newblock {EventPointMesh}: Human mesh recovery solely from event point clouds.
\newblock \emph{IEEE Transactions on Visualization and Computer Graphics},
  31\penalty0 (9):\penalty0 5593--5610, 2025.

\bibitem[Kim et~al.(2023)Kim, Chae, Jang, and Yoon]{Kim_2023_CVPR}
Taewoo Kim, Yujeong Chae, Hyun-Kurl Jang, and Kuk-Jin Yoon.
\newblock Event-based video frame interpolation with cross-modal asymmetric
  bidirectional motion fields.
\newblock In \emph{Proceedings of the IEEE/CVF Conference on Computer Vision
  and Pattern Recognition (CVPR)}, pages 18032--18042, 2023.

\bibitem[Kingma and Ba(2015)]{Kingma15iclr}
Diederik~P. Kingma and Jimmy~L. Ba.
\newblock Adam: A method for stochastic optimization.
\newblock \emph{Int. Conf. Learn. Representations ({ICLR})}, 2015.

\bibitem[Kirschstein et~al.(2023)Kirschstein, Qian, Giebenhain, Walter, and
  Nie\ss{}ner]{Kirschstein2023nersemble}
Tobias Kirschstein, Shenhan Qian, Simon Giebenhain, Tim Walter, and Matthias
  Nie\ss{}ner.
\newblock Nersemble: Multi-view radiance field reconstruction of human heads.
\newblock \emph{ACM Trans. Graph.}, 42\penalty0 (4), 2023.

\bibitem[Kohyama et~al.(2024)Kohyama, Munasinghe, and
  Sonoda]{Kohyama2024HumanScan}
Takuya Kohyama, Tharindu Munasinghe, and Shintaro Sonoda.
\newblock {3D} human scan with a moving event camera.
\newblock In \emph{Proceedings of the IEEE/CVF Conference on Computer Vision
  and Pattern Recognition Workshops (CVPRW)}, pages 2661--2670, 2024.

\bibitem[Li et~al.(2017)Li, Bolkart, Black, Li, and Romero]{FLAME}
Tianye Li, Timo Bolkart, Michael~J. Black, Hao Li, and Javier Romero.
\newblock Learning a model of facial shape and expression from {4D} scans.
\newblock \emph{ACM Transactions on Graphics, (Proc. SIGGRAPH Asia)},
  36\penalty0 (6), 2017.

\bibitem[Liang et~al.(2026)Liang, Yu, Ding, Jack, and
  Schyns]{liang2026selfieavatarrealtimeheadavatar}
Wei Liang, Hui Yu, Derui Ding, Rachael~E. Jack, and Philippe~G. Schyns.
\newblock Selfieavatar: Real-time head avatar reenactment from a selfie video,
  2026.

\bibitem[Liu et~al.(2025)Liu, Xu, Chang, Zhou, Zhao, Wang, and
  Yan]{liu2025timetracker}
Haoyue Liu, Jinghan Xu, Yi Chang, Hanyu Zhou, Haozhi Zhao, Lin Wang, and Luxin
  Yan.
\newblock Timetracker: Event-based continuous point tracking for video frame
  interpolation with non-linear motion.
\newblock In \emph{Proceedings of the Computer Vision and Pattern Recognition
  Conference}, pages 17649--17659, 2025.

\bibitem[Loper et~al.(2015)Loper, Mahmood, Romero, Pons-Moll, and Black]{SMPL}
Matthew Loper, Naureen Mahmood, Javier Romero, Gerard Pons-Moll, and Michael~J.
  Black.
\newblock {SMPL}: A skinned multi-person linear model.
\newblock \emph{ACM Transactions on Graphics (Proc. SIGGRAPH Asia)},
  34\penalty0 (6):\penalty0 248:1--248:16, 2015.

\bibitem[Lugaresi et~al.(2019)Lugaresi, Tang, Nash, McClanahan, Uboweja, Hays,
  Zhang, Chang, Yong, Lee, Chang, Hua, Georg, and Grundmann]{MediaPipe}
Camillo Lugaresi, Jiuqiang Tang, Hadon Nash, Chris McClanahan, Esha Uboweja,
  Michael Hays, Fan Zhang, Chuo-Ling Chang, Ming Yong, Juhyun Lee, Wan-Teh
  Chang, Wei Hua, Manfred Georg, and Matthias Grundmann.
\newblock Mediapipe: A framework for perceiving and processing reality.
\newblock In \emph{Third Workshop on Computer Vision for AR/VR at IEEE Computer
  Vision and Pattern Recognition (CVPR) 2019}, 2019.

\bibitem[Ma et~al.(2024)Ma, Guo, Chen, Xue, and Gu]{TimeLensXL}
Yongrui Ma, Shi Guo, Yutian Chen, Tianfan Xue, and Jinwei Gu.
\newblock {TimeLens-XL}: Real-time event-based video frame interpolation with
  large motion.
\newblock In \emph{Proceedings of the European Conference on Computer Vision
  (ECCV)}, 2024.

\bibitem[Ravi et~al.(2020)Ravi, Reizenstein, Novotny, Gordon, Lo, Johnson, and
  Gkioxari]{PyTorch3D}
Nikhila Ravi, Jeremy Reizenstein, David Novotny, Taylor Gordon, Wan-Yen Lo,
  Justin Johnson, and Georgia Gkioxari.
\newblock Accelerating {3D} deep learning with {PyTorch3D}.
\newblock In \emph{SIGGRAPH Asia 2020 Courses}. ACM, 2020.

\bibitem[Schoneveld et~al.(2025)Schoneveld, Chen, Davoli, Tang, Terazawa,
  Nishino, and Nie{\ss}ner]{schoneveld2025sheap}
Liam Schoneveld, Zhe Chen, Davide Davoli, Jiapeng Tang, Saimon Terazawa, Ko
  Nishino, and Matthias Nie{\ss}ner.
\newblock {SHeaP}: Self-supervised head geometry predictor learned via {2D}
  {G}aussians.
\newblock In \emph{Proceedings of the IEEE/CVF International Conference on
  Computer Vision (ICCV)}, pages 14162--14172, 2025.

\bibitem[Soukupov\'{a} and \v{C}ech(2016)]{Soukupova2016}
Tereza Soukupov\'{a} and Jan \v{C}ech.
\newblock Real-time eye blink detection using facial landmarks.
\newblock In \emph{21st Computer Vision Winter Workshop (CVWW)}, pages 1--8,
  2016.

\bibitem[Stoffregen and Kleeman(2019)]{Stoffregen19cvpr}
Timo Stoffregen and Lindsay Kleeman.
\newblock Event cameras, contrast maximization and reward functions: an
  analysis.
\newblock In \emph{{IEEE} Conf. Comput. Vis. Pattern Recog. (CVPR)}, 2019.

\bibitem[Tulyakov et~al.(2021)Tulyakov, Gehrig, Georgoulis, Erbach, Gehrig, Li,
  and Scaramuzza]{TimeLens}
Stepan Tulyakov, Daniel Gehrig, Stamatios Georgoulis, Julius Erbach, Mathias
  Gehrig, Yuanyou Li, and Davide Scaramuzza.
\newblock {TimeLens}: Event-based video frame interpolation.
\newblock In \emph{Proceedings of the IEEE/CVF Conference on Computer Vision
  and Pattern Recognition (CVPR)}, pages 4417--4426, 2021.

\bibitem[Tulyakov et~al.(2022)Tulyakov, Bochicchio, Gehrig, Georgoulis, Li, and
  Scaramuzza]{TimeLensPP}
Stepan Tulyakov, Alfredo Bochicchio, Daniel Gehrig, Stamatios Georgoulis,
  Yuanyou Li, and Davide Scaramuzza.
\newblock {Time Lens++}: Event-based frame interpolation with parametric
  non-linear flow and multi-scale fusion.
\newblock In \emph{Proceedings of the IEEE/CVF Conference on Computer Vision
  and Pattern Recognition (CVPR)}, pages 17451--17460, 2022.

\bibitem[Wang et~al.(2022)Wang, Chaney, and Daniilidis]{EVAC3D}
Ziyun Wang, Kenneth Chaney, and Kostas Daniilidis.
\newblock {EvAC3D}: From event-based apparent contours to {3D} models via
  continuous visual hulls.
\newblock In \emph{Proceedings of the European Conference on Computer Vision
  (ECCV)}, pages 284--299. Springer Nature Switzerland, 2022.

\bibitem[Xu et~al.(2020)Xu, Xu, Golyanik, Habermann, Fang, and
  Theobalt]{EventCap}
Lan Xu, Weipeng Xu, Vladislav Golyanik, Marc Habermann, Lu Fang, and Christian
  Theobalt.
\newblock {EventCap}: Monocular {3D} capture of high-speed human motions using
  an event camera.
\newblock In \emph{Proceedings of the IEEE/CVF Conference on Computer Vision
  and Pattern Recognition (CVPR)}, pages 4968--4978, 2020.

\bibitem[Xu et~al.(2024)Xu, Chandran, Weiss, Gross, Zoss, and
  Bradley]{Xu2024NeuralHeads}
Yingyan Xu, Prashanth Chandran, Sebastian Weiss, Markus Gross, Gaspard Zoss,
  and Derek Bradley.
\newblock Artist-friendly relightable and animatable neural heads.
\newblock In \emph{Proceedings of the IEEE/CVF Conference on Computer Vision
  and Pattern Recognition}, pages 2457--2467, 2024.

\bibitem[Yan et~al.(2025)Yan, Ward, Tang, and Du]{Yan_2025_WACV}
Peizhi Yan, Rabab Ward, Qiang Tang, and Shan Du.
\newblock Gaussian deja-vu: Creating controllable {3D} {Gaussian} head-avatars
  with enhanced generalization and personalization abilities.
\newblock In \emph{Proceedings of the Winter Conference on Applications of
  Computer Vision (WACV)}, pages 276--286, 2025.

\bibitem[Zhang et~al.(2025)Zhang, Li, Liu, Wang, Chen, Xue, and
  Guo]{zhang2025egvd}
Ziran Zhang, Xiaohui Li, Yihao Liu, Yujin Wang, Yueting Chen, Tianfan Xue, and
  Shi Guo.
\newblock Egvd: Event-guided video diffusion model for physically realistic
  large-motion frame interpolation.
\newblock In \emph{Proceedings of the IEEE/CVF International Conference on
  Computer Vision}, pages 3923--3932, 2025.

\bibitem[Zielonka et~al.(2022)Zielonka, Bolkart, and Thies]{MICA}
Wojciech Zielonka, Timo Bolkart, and Justus Thies.
\newblock Towards metrical reconstruction of human faces.
\newblock In \emph{European Conference on Computer Vision (ECCV)}, pages
  250--269. Springer, 2022.

\bibitem[Zou et~al.(2021)Zou, Guo, Zuo, Wang, Wang, Hu, Chen, Gong, and
  Cheng]{zou2021eventhpe}
Shihao Zou, Chuan Guo, Xinxin Zuo, Sen Wang, Pengyu Wang, Xiaoqin Hu, Shoushun
  Chen, Minglun Gong, and Li Cheng.
\newblock {EventHPE}: Event-based {3D} human pose and shape estimation.
\newblock In \emph{Proceedings of the IEEE/CVF International Conference on
  Computer Vision (ICCV)}, pages 10976--10985, 2021.

\end{thebibliography}
\end{document}